\documentclass[10pt,twocolumn,letterpaper]{article}

\usepackage[pagenumbers]{cvpr}

\usepackage{colortbl}
\definecolor{panwsrrow}{RGB}{225,255,255}

\definecolor{cvprblue}{rgb}{0.21,0.49,0.74}
\usepackage[breaklinks,colorlinks,allcolors=cvprblue]{hyperref}

\def\confName{CVPR}
\def\confYear{2027}

\title{PanWSR: Frequency Conditioned Wavelet Scale Recurrent Fusion\\for Pansharpening}

\author{%
  Jiancheng Wang, Wei Wang, Lipu Peng, Yannan Chen, Sicheng Zhang\\
  Cong Wang, Haifeng Xia, Yuanting Yan, Chao Huang
}
\hypersetup{
  pdftitle={PanWSR: Frequency Conditioned Wavelet Scale Recurrent Fusion for Pansharpening},
  pdfauthor={Jiancheng Wang, Wei Wang, Lipu Peng, Yannan Chen, Sicheng Zhang, Cong Wang, Haifeng Xia, Yuanting Yan, Chao Huang}
}

\begin{document}
\maketitle
\begin{abstract}
Pansharpening aims to reconstruct images with high spatial and spectral fidelity by combining panchromatic and low-resolution multispectral observations.
Wavelet decomposition provides a natural basis for separating structural information from directional details.
However, multiscale fusion with independent blocks lacks explicit control over how coarse structural context is retained and refined at finer scales.
We propose PanWSR, a Wavelet Scale-Recurrent Fusion Network that addresses this limitation through frequency-conditioned state updates.
PanWSR carries a hidden state from coarse to fine scales and uses a shared update rule to progressively refine the fusion context.
At its core is a Frequency-Conditioned Shared Recurrent Cell (FCSRC), where low-frequency panchromatic features and multispectral fusion features form the state observation, while directional high-frequency features modulate the recurrent gates.
This design allows fine-scale directional information to control the retention of existing structure and the incorporation of new information.
The updated state guides low-frequency correction to preserve the spectral reference, followed by direction-aware high-frequency injection to regulate spatial detail reconstruction.
Together, these components coordinate structural refinement and detail reconstruction while preserving spectral information.
Experiments on WorldView-3, QuickBird, and GaoFen-2 demonstrate competitive performance in spatial detail reconstruction and spectral preservation, with the best or tied-best results in 10 of 12 dataset--metric combinations under reduced-resolution evaluation.
\end{abstract}
    
\section{Introduction}
\label{sec:introduction}

\begin{figure}[t]
    \centering
    \includegraphics[width=\linewidth]{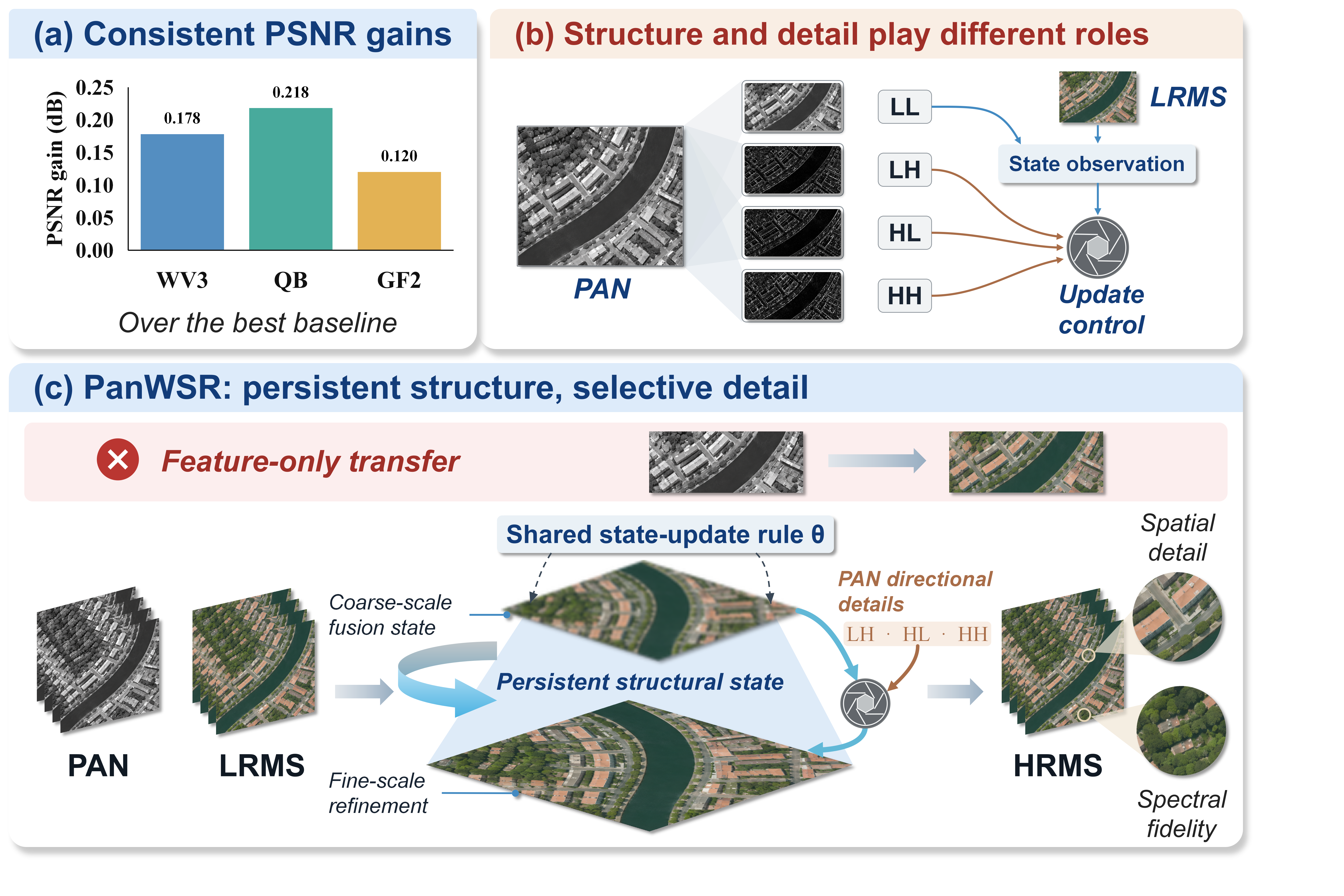}
    \caption{Illustration of the motivation for PanWSR. (a) PSNR gains over the best baseline on WorldView-3 (WV3), QuickBird (QB), and GaoFen-2 (GF2). (b) The PAN low-frequency component and the MS-oriented fusion reference form the state observation, while directional PAN high-frequency components guide state updates. (c) Compared with feature-only transfer across independent stages, PanWSR maintains a structural state across scales and selectively uses directional PAN details for coarse-to-fine refinement while retaining the MS-derived spectral reference.}
    \label{fig:motivation}
\end{figure}

Earth-observation satellites commonly acquire a high-spatial-resolution panchromatic (PAN) image together with a lower-spatial-resolution multispectral (LRMS) image. Pansharpening combines these complementary observations to reconstruct a high-resolution multispectral (HRMS) image. The resulting product supports land-cover mapping, environmental monitoring, urban analysis, and other remote-sensing applications \cite{wald1997fusion,vivone2021benchmark}. The challenge is to enhance spatial structures without changing the spectral content of the LRMS image. Insufficient detail injection produces blurred boundaries, whereas excessive injection causes spatial artifacts and spectral distortion. Practical methods must therefore balance spatial enhancement, spectral fidelity, and efficiency. This balance becomes harder in dense, heterogeneous scenes.

The development of pansharpening has followed a clear progression from handcrafted fusion rules to learned spatial--spectral interaction. Early component-substitution (CS) methods replaced or modulated an intensity-like component of the multispectral image. Multiresolution-analysis (MRA) methods instead extracted spatial details through pyramids, filtering, or wavelet transforms and injected them into an interpolated MS image \cite{otazu2005introduction}. These approaches established the physical principles of spatial-detail extraction and spectral preservation. However, their fixed priors and handcrafted injection coefficients are difficult to adapt to diverse sensors and complex scene structures. Their performance can vary substantially across imaging conditions.

Deep learning replaced fixed injection rules with data-driven feature fusion. PNN first learned a direct nonlinear mapping from PAN and LRMS observations to HRMS targets \cite{masi2016pansharpening}. PanNet introduced residual learning in the high-pass domain and improved transfer across sensors \cite{yang2017pannet}. Later CNNs explored detail-injection residual learning \cite{deng2021fusionnet}. These models substantially improve local detail reconstruction. Nevertheless, many multiscale networks still assign independent transformations to different resolutions. Feature propagation alone does not guarantee that coarse structures and fine details follow a consistent update rule. This limitation becomes pronounced when spatial scales differ.

Attention mechanisms and global interaction modules have therefore become prominent. Vision-transformer models capture broader dependencies between PAN textures and MS spectra \cite{zhou2022panformer}, while bilateral attention strengthens heterogeneous feature interaction in complex scenes \cite{guo2024mbafn}. Recent studies also pursue adaptive spatial operators and pretrained priors \cite{wang2025arc,cao2025panadapter}. The latest architectures continue this direction through heterogeneous progressive feature modeling \cite{ai2026pamnet}. In parallel, state-space models offer an efficient alternative to quadratic global attention. Pan-Mamba extends selective state modeling to spatial--spectral fusion \cite{he2025pan}, building on linear-time selective state-space modeling \cite{gu2023mamba}. Recent S$^3$Mamba further investigates spatial--spectral synergistic state-space interaction \cite{yan2026s3mamba}. Despite their strong representation ability, global interaction remains expensive at full spatial resolution. More importantly, long-range modeling alone does not specify how a fusion state should evolve from coarse structures to fine directional details. A structured transition mechanism is therefore still required.

Diffusion models have recently introduced powerful generative priors into pansharpening. Modern diffusion formulations learn image distributions through iterative denoising \cite{ho2020ddpm}. PanDiff adapted conditional diffusion to pansharpening, while SSDiff incorporated spatial--spectral priors and frequency-aware generation \cite{meng2023pandiff,zhong2024ssdiff}. KSDiff further explores kernel-space generation \cite{jin2025kernel}. In 2026, NODiff, modality-prior progressive diffusion, resolution-progressive diffusion, and neural Schr\"odinger bridge matching introduced neural-operator priors, progressive generation, and transport-based distribution matching \cite{hou2026nodiff,zhao2026mpadiff,wu2026rpd,cao2026nsbm}. These methods demonstrate the value of learned generative priors for complex image restoration. In a deterministic fusion framework, coarse structural context, directional PAN details, and the multispectral reference must still be coordinated across resolution scales. A frequency-guided state transition can carry structural information forward, regulate the incorporation of new details, and maintain spectral consistency throughout the coarse-to-fine fusion and reconstruction process.

Frequency-domain learning provides a complementary perspective. Wavelets decompose an image into a low-frequency component and horizontal, vertical, and diagonal high-frequency components \cite{mallat1989theory}. Wavelet pansharpening showed that such a decomposition can separate spectral structures from spatial details \cite{otazu2005introduction}. Recent methods revisit this idea with learned frequency compensation and wavelet attention \cite{zhao2022cfdcn,huang2025wfanet}. However, most frequency-aware networks treat wavelet bands as features, attention inputs, or reconstruction coefficients. They do not explicitly use directional frequencies to control a persistent fusion state across scales. Moreover, independently parameterized stages weaken scale consistency and introduce redundant fusion modules. Explicit frequency guidance within a unified cross-scale state transition remains necessary.

To address these limitations, we propose \textbf{PanWSR}, a \textbf{W}avelet \textbf{S}cale-\textbf{R}ecurrent fusion network for pansharpening, as illustrated in Fig.~\ref{fig:overview}. PanWSR formulates coarse-to-fine wavelet fusion as recurrent state evolution. It first constructs a coarse fusion state and then propagates both the hidden state and coarse feature context to the fine stage. The recurrent parameters are shared across stages, encouraging a scale-consistent update rule without duplicating the main state fusion unit. Central to PanWSR is the Frequency-Conditioned Shared Recurrent Cell (FCSRC). PAN low-frequency components and MS features form the state observation, while directional PAN high-frequency components condition the recurrent gates. Consequently, high-frequency information determines what should be preserved and updated rather than being injected indiscriminately. PanWSR employs Direction-Aware High-Frequency Injection (DAHI) to control horizontal, vertical, and diagonal details, and Level-wise Low-Frequency Correction (LLFC) to reduce spectral bias before inverse wavelet reconstruction. Depthwise convolution and local window attention are combined in the recurrent operator to model local structures and regional dependencies without full-image global attention \cite{liu2021swin}. This organization keeps the fusion process compact and its state updates readily interpretable.

The main contributions are summarized as follows:
\begin{itemize}
    \item We introduce PanWSR, which models coarse-to-fine pansharpening as a scale-recurrent state-evolution process. A shared recurrent unit explicitly transfers structural context across scales and learns a consistent fusion rule.
    \item We develop FCSRC, DAHI, and LLFC to coordinate frequency-conditioned state updating, direction-aware detail injection, and low-frequency spectral correction.
    \item Extensive experiments on WorldView-3, QuickBird, and GaoFen-2 show that PanWSR achieves the best or tied-best results on 10 of 12 metrics. It improves PSNR by 0.178, 0.218, and 0.120~dB over the strongest baseline on the three datasets, respectively, while consistently preserving spectral fidelity and spatial structures.
\end{itemize}

\section{Related Work}
\label{sec:related_work}

\subsection{Traditional and CNN-Based Pansharpening}

Traditional pansharpening methods mainly include component substitution, multiresolution analysis, and optimization-based fusion.
Component-substitution methods replace or modulate an intensity component to inject PAN structures \cite{tu2004fast,aiazzi2007improving}.
Multiresolution methods extract spatial details through pyramids, filters, or wavelet transforms \cite{nunez1999multiresolution,otazu2005introduction,aiazzi2006mtf}, whereas optimization-based approaches formulate fusion as a regularized inverse problem \cite{palsson2014tv}.
Recent unsupervised coefficient learning further makes variational priors trainable \cite{xiao2026uclv}.
Although these methods are physically interpretable, their handcrafted priors and injection rules are difficult to adapt to different sensors and scene contents across varied imaging conditions.

CNN-based methods learn spatial--spectral mappings directly from training data.
PNN established the direct prediction paradigm, while PanNet introduced residual learning in the high-pass domain \cite{masi2016pansharpening,yang2017pannet}.
Subsequent methods studied residual detail injection and full-resolution learning \cite{deng2021fusionnet,ciotola2022fullres}.
Model-guided networks embedded gradient-projection optimization into trainable architectures \cite{xu2021gppnn}, while deep multiresolution networks strengthened cross-scale feature extraction \cite{xie2024dmrf}.
Unsupervised cycle-consistent learning reduces dependence on paired supervision \cite{he2024doublecycle}.
Joint-modality recursive training instead uses parameter sharing to improve parameter efficiency in supervised pansharpening \cite{li2024jmrt}.
These models improve local reconstruction, but multiscale stages are commonly optimized as separate transformations.
PanWSR instead introduces an explicit recurrent state and shares its update rule between coarse and fine scales under directional frequency guidance.

\subsection{Global Interaction and Generative Priors}

Transformer methods use attention to exchange spatial and spectral information across broader regions.
PanFormer and HyperTransformer model interactions between modalities using Transformers \cite{zhou2022panformer,bandara2022hypertransformer}.
Multiscale bilateral attention strengthens heterogeneous feature fusion \cite{guo2024mbafn}.
Recent methods explore adaptive spatial operators, pretrained priors, and generalization across sensors \cite{wang2025arc,cao2025panadapter,cui2025generalizability}.
Flexible attention across two domains and PAMNet continue this direction through adaptive interaction and progressive heterogeneous feature modeling in pansharpening \cite{yang2026ddft,ai2026pamnet}.

State-space models provide an efficient alternative to quadratic global attention.
Pan-Mamba and MambaFuse introduce selective state modeling into pansharpening and multimodal fusion \cite{he2025pan,talbi2025mambafuse}, building on the linear-time Mamba architecture \cite{gu2023mamba}.
S$^3$Mamba and PHoM study synergistic and higher-order spatial--spectral state transitions \cite{yan2026s3mamba,gao2026phom}.
Unlike these full-image sequence models, PanWSR treats resolution scales as a short sequence and focuses on the evolution of a frequency-conditioned fusion state driven by directional wavelet bands.

Diffusion models learn the conditional distribution of HRMS images through iterative denoising.
PanDiff introduces conditional diffusion for pansharpening, while PDDM and SSDiff incorporate dual-branch and spatial--spectral priors \cite{meng2023pandiff,chen2024pddm,zhong2024ssdiff}.
KSDiff performs generation in a compact kernel space \cite{jin2025kernel}.
Recent methods explore neural-operator priors, progressive generation, and transport-based distribution matching \cite{hou2026nodiff,zhao2026mpadiff,wu2026rpd,cao2026nsbm}.
These approaches provide expressive generative priors for pansharpening.

\subsection{Frequency-Aware and Recurrent Fusion}

Wavelets separate low-frequency structures from horizontal, vertical, and diagonal details \cite{mallat1989theory}.
Learned frequency compensation, multilevel framelet modeling, and wavelet attention use this decomposition to improve pansharpening \cite{zhao2022cfdcn,wang2023frmlnet,huang2025wfanet}.
However, existing frequency-aware methods mainly treat subbands as feature inputs or reconstruction coefficients.
They do not explicitly use directional frequencies to control a persistent cross-scale fusion state.

Recurrent units preserve information across sequential observations \cite{cho2014gru}.
PanWSR interprets coarse and fine scales as a short sequence within the recurrent framework.
Its shared FCSRC transfers the hidden state across scales and conditions state updating on wavelet frequencies.
DAHI and LLFC then reconstruct directional high-frequency details and correct low-frequency spectral bias, respectively.
This design differs from conventional recursive refinement because recurrence is imposed on the fusion rule itself rather than only on intermediate features.

\section{Proposed Method}
\label{sec:method}

\begin{figure*}[t]
    \centering
    \includegraphics[width=\textwidth]{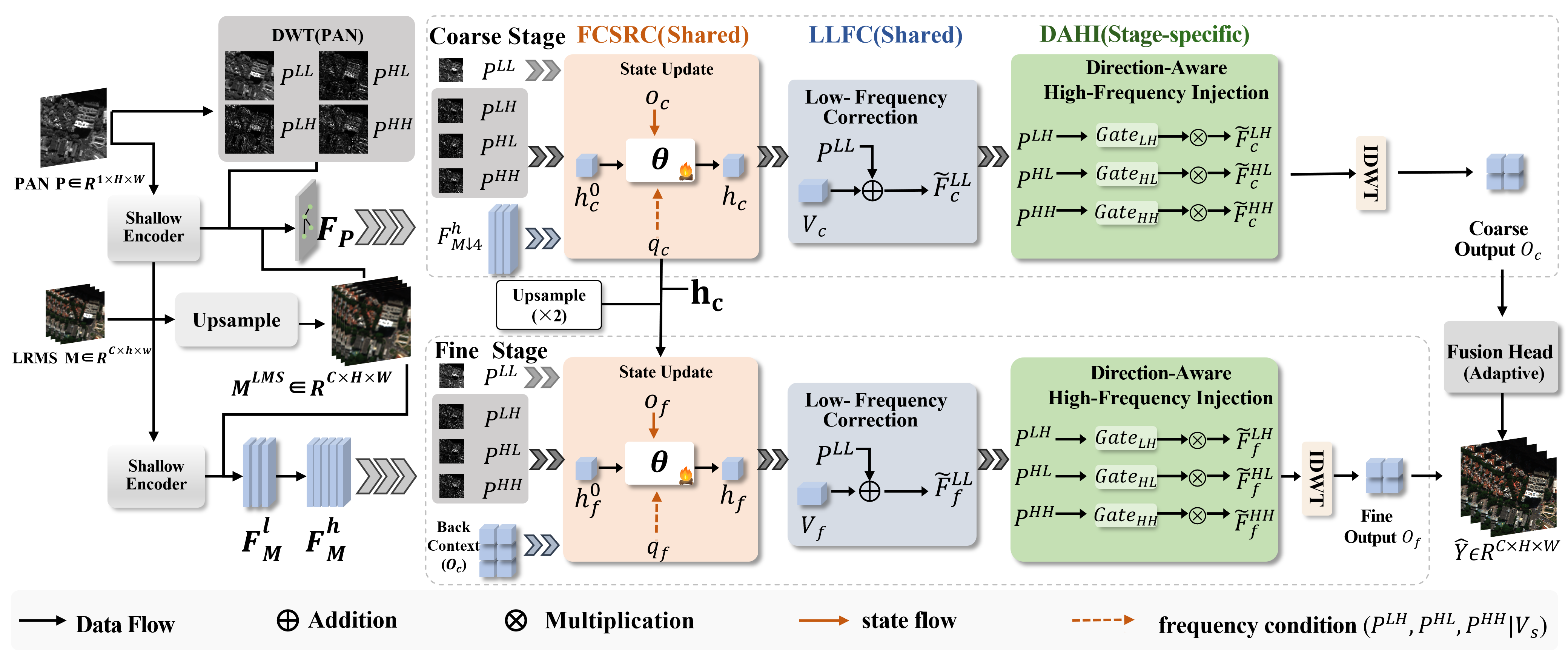}
    \caption{Architecture of PanWSR. FCSRC transfers the recurrent state
    from the coarse stage to the fine stage. LLFC and DAHI reconstruct
    complementary low- and high-frequency components before inverse
    wavelet transformation.}
    \label{fig:overview}
\end{figure*}

Let $\mathbf{P}\in\mathbb{R}^{1\times H\times W}$, $\mathbf{M}\in\mathbb{R}^{C\times h\times w}$, and $\mathbf{M}^{\mathrm{LMS}}\in\mathbb{R}^{C\times H\times W}$ denote the PAN, LRMS, and interpolated MS images, respectively, where $H=rh$, $W=rw$, and $r=4$ in our setting. PanWSR reconstructs an HRMS image $\widehat{\mathbf{Y}}$ through deterministic coarse-to-fine wavelet fusion. As shown in Fig.~\ref{fig:overview}, the network consists of four main components: a Wavelet Scale-Recurrent framework, a Frequency-Conditioned Shared Recurrent Cell (FCSRC), Level-wise Low-Frequency Correction (LLFC), and Direction-Aware High-Frequency Injection (DAHI). Shallow encoders first generate PAN and MS features. The coarse stage then produces a fusion context and a hidden state, both of which initialize the fine stage. At each stage, FCSRC updates the state under frequency guidance; LLFC and DAHI subsequently reconstruct the low- and high-frequency components before inverse wavelet transformation. This separates cross-scale state evolution from frequency-band reconstruction while maintaining MS-derived spectral guidance at both stages of the recurrent fusion process.

The LRMS image is upsampled by a convolution--PixelShuffle residual over $\mathbf{M}^{\mathrm{LMS}}$, yielding an MS image base $\mathbf{M}^{\mathrm{up}}\in\mathbb{R}^{C\times H\times W}$. We denote its encoded high-resolution MS feature, the encoded LRMS feature, and the PAN feature by $\mathbf{F}_{M}^{h}$, $\mathbf{F}_{M}^{l}$, and $\mathbf{F}_{P}$, respectively.

\subsection{Wavelet Scale-Recurrent Framework}
\label{sec:scale_recurrent}

Conventional multistage networks often process different scales using independent transformations. PanWSR instead regards scale as a short sequence and explicitly evolves the fusion state from coarse to fine:
\begin{equation}
\left\{
\begin{aligned}
 (\mathbf{O}_{c},\mathbf{h}_{c})
 &=\mathcal{S}_{c}\big(\mathcal{D}_{2}(\mathbf{F}_{P}),
 \mathcal{D}_{4}(\mathbf{F}_{M}^{h}),\mathbf{F}_{M}^{l},\mathbf{0}\big),\\
 (\mathbf{O}_{f},\mathbf{h}_{f})
 &=\mathcal{S}_{f}\big(\mathbf{F}_{P},\mathcal{D}_{2}(\mathbf{F}_{M}^{h}),
 \mathbf{O}_{c},\mathcal{U}_{2}(\mathbf{h}_{c})\big).
\end{aligned}
\right.
\label{eq:stage_schedule}
\end{equation}
Here $\mathcal{D}_{k}$ denotes downsampling by $k$, and $\mathcal{U}_{2}$ upsamples the state by two. Coarse-stage PAN features have size $H/2\times W/2$; their DWT bands, MS input, and state have size $H/4\times W/4$. Fine-stage bands and state have size $H/2\times W/2$. Thus, $\mathbf{O}_{c}$ supplies reconstruction context, while $\mathcal{U}_{2}(\mathbf{h}_{c})$ initializes the fine-stage state. Only the recurrent low-frequency pathway is shared across scales; the value, high-frequency, and output branches remain stage-specific for distinct reconstruction needs.

For a stage $\mathcal{S}_{s}$, $s\in\{c,f\}$, let
$(\mathbf{P}_{s},\mathbf{L}_{s},\mathbf{B}_{s},\mathbf{h}_{s}^{0})$
denote its PAN feature, current MS feature, back context, and initial state.
Haar DWT is applied only to the PAN feature:
\begin{equation}
    [\mathbf{P}_{s}^{LL},\mathbf{P}_{s}^{LH},
    \mathbf{P}_{s}^{HL},\mathbf{P}_{s}^{HH}]
    =\operatorname{DWT}(\mathbf{P}_{s}).
    \label{eq:dwt}
\end{equation}
The $LL$ band represents the main structure, whereas the other three
bands describe directional details
\cite{mallat1989theory,daubechies1992ten}.
Instead of decomposing the MS feature, PanWSR constructs an MS-oriented
fusion reference from PAN-$LL$, the current MS feature, and the back context:
\begin{equation}
    \mathbf{V}_{s}
    =\Phi_{s}(\mathbf{P}_{s}^{LL},\mathbf{L}_{s},\mathbf{B}_{s}),
    \label{eq:value_feature}
\end{equation}
where $\Phi_s$ contains learnable projection, weighting, and refinement. The resulting $\mathbf{V}_{s}$ is shared by the subsequent state-update and band-reconstruction modules. This keeps the MS stream as a common spectral reference throughout state updating and band reconstruction. Its detailed implementation is provided in the supplementary material.

\subsection{Frequency-Conditioned Shared Recurrent Cell}
\label{sec:fcsrc}

FCSRC is the core of scale-recurrent fusion. Its state observation $\mathbf{o}_{s}$ is formed from the PAN low-frequency component and $\mathbf{V}_{s}$, while a frequency condition $\mathbf{q}_{s}$ is generated from the three PAN directional bands under the guidance of $\mathbf{V}_{s}$. FCSRC then updates the hidden state as:
\begin{equation}
    \mathbf{h}_{s}
    =\operatorname{FCSRC}_{\theta}
    (\mathbf{o}_{s},\mathbf{h}_{s}^{0};\mathbf{q}_{s}),
    \label{eq:fcsrc}
\end{equation}
where the parameters $\theta$ are shared between $s=c$ and $s=f$. Inside the cell, $\mathbf{q}_{s}$ provides additive modulation to the reset and update gates. Therefore, directional PAN details determine how much structure is retained and how much information is written into the state, rather than being injected indiscriminately into MS channels. This separation is deliberate: low-frequency content defines the state representation, while directional frequencies control its transition as fusion proceeds from coarse to fine scales.

The recurrent operators use a hidden-state width $d_h=128$ and combine a depthwise convolution of kernel size $k=7$ with four-head attention in local windows of size $w=8$. The convolutional branch captures local structures, while the attention branch models regional dependencies without full-image quadratic attention. The gate equations, operator layout, and initialization strategy are deferred to the supplementary material. The updated $\mathbf{h}_{s}$ is passed to LLFC, and $\mathbf{h}_{c}$ is transferred to the fine stage through Eq.~\eqref{eq:stage_schedule} to initialize its recurrent state.

\subsection{Level-Wise Low-Frequency Correction}
\label{sec:llfc}

The low-frequency branch should preserve the spectral base while incorporating the structural state. LLFC takes $\mathbf{h}_{s}$, $\mathbf{o}_{s}$, $\mathbf{V}_{s}$, and $\mathbf{P}_{s}^{LL}$ as inputs and predicts a residual correction:
\begin{equation}
    \widetilde{\mathbf{F}}_{s}^{LL}
    =\mathbf{V}_{s}
    +\mathcal{L}_{\theta_L}
    (\mathbf{h}_{s},\mathbf{o}_{s},\mathbf{V}_{s},\mathbf{P}_{s}^{LL}),
    \label{eq:llfc}
\end{equation}
where $\mathcal{L}_{\theta_L}$ includes hidden-state decoding and low-frequency refinement. This residual form treats $\mathbf{V}_{s}$ as the spectral reference and learns only the correction needed to mitigate low-frequency spectral bias. The correction thus addresses structural mismatch without replacing the MS baseline. Because LLFC belongs to the shared recurrent pathway, the same correction rule is used at the coarse and fine stages. Its output $\widetilde{\mathbf{F}}_{s}^{LL}$ also provides spectral context for DAHI during directional gate prediction at both scales.

\subsection{Direction-Aware High-Frequency Injection}
\label{sec:dahi}

DAHI reconstructs the three directional detail bands without using a common injection weight. Let $\overline{\mathbf{P}}_{s}^{d}$ denote the projected PAN detail of band $d$, and let $\mathcal{D}=\{LH,HL,HH\}$. For each direction, DAHI produces:
\begin{equation}
    \widetilde{\mathbf{F}}_{s}^{d}
    =\mathbf{V}_{s}
    +\alpha_{\mathrm{HF}}\mathcal{A}_{s}^{d}
    (\widetilde{\mathbf{F}}_{s}^{LL},\mathbf{V}_{s},
    \{\overline{\mathbf{P}}_{s}^{b}\}_{b\in\mathcal{D}})
    \odot\overline{\mathbf{P}}_{s}^{d},
    \quad d\in\mathcal{D},
    \label{eq:dahi}
\end{equation}
where $\mathcal{A}_{s}^{d}$ predicts a stage-specific directional gate and $\alpha_{\mathrm{HF}}=1$ is the adopted injection scale. Each gate observes all three projected bands, allowing cross-directional context. The gated PAN detail is added to $\mathbf{V}_{s}$, retaining the MS-oriented reference in each reconstructed band.

The LLFC output and the three DAHI outputs are first recombined by inverse DWT to produce $\mathbf{Q}_{s}$. A lightweight parallel PAN-detail path supplies an auxiliary feature $\mathbf{D}_{s}^{P}$, and the current-stage result is:
\begin{equation}
    \mathbf{O}_{s}
    =\mathcal{R}_{s}^{O}
    (\mathbf{D}_{s}^{P}+\eta_{s}(\mathbf{Q}_{s})),
    \label{eq:stage_reconstruction}
\end{equation}
where $\eta_s$ projects $\mathbf{Q}_s$ to the feature space of $\mathbf{D}_s^P$, and $\mathcal{R}_{s}^{O}$ performs local refinement. The auxiliary detail path is not part of the proposed recurrent contribution; its structure is provided in the supplementary material. The coarse-stage $\mathbf{O}_{c}$ and $\mathbf{h}_{c}$ initialize the fine stage through Eq.~\eqref{eq:stage_schedule}, which produces $\mathbf{O}_{f}$ for subsequent full-resolution reconstruction.

\subsection{Final Reconstruction and Objective}
\label{sec:reconstruction_loss}

Finally, an adaptive fusion head combines the full-resolution PAN feature, the high-resolution MS feature, and $\mathbf{O}_{f}$. The fused feature is projected to the MS image space and added to the upsampled MS base $\mathbf{M}^{\mathrm{up}}$:
\begin{equation}
    \widehat{\mathbf{Y}}
    =\phi\!\left(
    \mathbf{M}^{\mathrm{up}}
    +\lambda\mathcal{C}_{\mathrm{out}}
    (\mathcal{F}_{\mathrm{out}}
    (\mathbf{F}_{P},\mathbf{F}_{M}^{h},\mathbf{O}_{f}))
    \right),
    \label{eq:final_output}
\end{equation}
where $\lambda$ is a learnable residual scale, $\mathcal{F}_{\mathrm{out}}$ denotes adaptive three-way fusion, $\mathcal{C}_{\mathrm{out}}$ projects to $C$ MS bands, and $\phi$ denotes the output activation. PanWSR is trained end to end using the following pixelwise reconstruction loss:
\begin{equation}
    \mathcal{L}_{\mathrm{rec}}
    =\frac{1}{N}\sum_{i=1}^{N}
    \|\widehat{\mathbf{Y}}_{i}-\mathbf{Y}_{i}\|_{1}.
    \label{eq:training_loss}
\end{equation}

\section{Experiments}
\label{sec:experiments}

\subsection{Experimental Settings}
\label{sec:settings}

\textbf{Datasets and Protocols}
We conduct experiments on WorldView-3 (WV3), QuickBird (QB), and
GaoFen-2 (GF2) from PanCollection
\cite{deng2022benchmark,vivone2021benchmark}.
WV3 contains eight MS bands, whereas QB and GF2 contain four.
Following Wald's protocol \cite{wald1997fusion}, we generate
reduced-resolution (RR) data with a scale factor of four.
The WV3, QB, and GF2 splits contain
9,714/1,080/20, 17,139/1,905/20, and 19,809/2,201/20
training/validation/test samples, respectively.
Training and validation use \(64\times64\) PAN, upsampled-MS, and HRMS
patches with corresponding \(16\times16\) LRMS patches.
Each RR test sample contains a \(256\times256\) PAN image and HRMS
reference together with a \(64\times64\) LRMS image.
We also evaluate original-resolution WV3 observations without
reference HRMS images.

\textbf{Metrics}
At RR, we report PSNR, SAM, ERGAS, and Q8/Q4.
PSNR and Q8/Q4 measure pixel fidelity and spatial--spectral
similarity, while SAM and ERGAS measure spectral and global
distortion.
At full resolution, we use the spectral distortion
\(D_{\lambda}^{(K)}\), spatial distortion \(D_s\), and HQNR
\cite{vivone2021benchmark}.
Higher PSNR, Q8/Q4, and HQNR are preferred, while the remaining
metrics favor lower values.

\textbf{Implementation Details}
Inputs are converted to 32-bit floating point and normalized by the
sensor-specific dynamic range (2,047 for WV3 and QB; 1,023 for GF2).
PanWSR is trained for 240 epochs using AdamW
(\(\beta_1=0.9,\beta_2=0.999\)), a batch size of 32, an initial
learning rate of \(9\times10^{-4}\), and weight decay \(10^{-8}\).
A cosine schedule decreases the learning rate to \(10^{-7}\).
We optimize the \(\ell_1\) reconstruction loss in
Eq.~\eqref{eq:training_loss}, clip the global gradient norm to 1.0,
and use random seed 1.
Experiments are implemented in PyTorch 2.12.1 with CUDA 13.0 and run
on one NVIDIA RTX PRO 6000 Blackwell Server Edition GPU.

\begin{table*}[t]
    \centering
    \caption{Quantitative comparison under the reduced-resolution protocol. The best and second-best results are shown in bold and underlined, respectively.}
    \label{tab:rr_results}
    \scriptsize
    \setlength{\tabcolsep}{2.2pt}
    \renewcommand{\arraystretch}{0.92}
    \resizebox{\textwidth}{!}{
    \begin{tabular}{lcccccccccccc}
        \toprule
        Method &
        \multicolumn{4}{c}{WV3} &
        \multicolumn{4}{c}{QB} &
        \multicolumn{4}{c}{GF2} \\
        \cmidrule(lr){2-5}\cmidrule(lr){6-9}\cmidrule(lr){10-13}
        & PSNR$\uparrow$ & SAM$\downarrow$ & ERGAS$\downarrow$ & Q8$\uparrow$
        & PSNR$\uparrow$ & SAM$\downarrow$ & ERGAS$\downarrow$ & Q4$\uparrow$
        & PSNR$\uparrow$ & SAM$\downarrow$ & ERGAS$\downarrow$ & Q4$\uparrow$ \\
        \midrule
        MTF-GLP-FS~\cite{aiazzi2006mtf}
        & 32.963 & 5.316 & 4.700 & 0.833
        & 32.709 & 7.792 & 7.373 & 0.835
        & 35.540 & 1.655 & 1.589 & 0.897 \\
        BDSD-PC~\cite{vivone2019bdsd}
        & 32.970 & 5.428 & 4.697 & 0.829
        & 32.550 & 8.085 & 7.513 & 0.831
        & 35.180 & 1.681 & 1.667 & 0.892 \\
        TV~\cite{palsson2014tv}
        & 32.381 & 5.692 & 4.855 & 0.795
        & 32.136 & 7.510 & 7.690 & 0.821
        & 35.237 & 1.911 & 1.737 & 0.907 \\
        PNN~\cite{masi2016pansharpening}
        & 37.313 & 3.677 & 2.681 & 0.893
        & 36.942 & 5.181 & 4.468 & 0.918
        & 39.071 & 1.048 & 1.057 & 0.960 \\
        PanNet~\cite{yang2017pannet}
        & 37.346 & 3.613 & 2.664 & 0.891
        & 34.678 & 5.767 & 5.859 & 0.885
        & 40.243 & 0.997 & 0.919 & 0.967 \\
        DiCNN~\cite{he2019dicnn}
        & 37.390 & 3.592 & 2.672 & 0.900
        & 35.781 & 5.367 & 5.133 & 0.904
        & 38.906 & 1.053 & 1.081 & 0.959 \\
        FusionNet~\cite{deng2021fusionnet}
        & 38.047 & 3.324 & 2.465 & 0.904
        & 37.540 & 4.904 & 4.156 & 0.925
        & 39.639 & 0.974 & 0.988 & 0.964 \\
        U2Net~\cite{peng2023u2net}
        & 39.117 & 2.888 & 2.149 & 0.920
        & 38.065 & 4.642 & 3.987 & 0.931
        & 43.379 & 0.714 & 0.632 & 0.981 \\
        CANNet~\cite{duan2024cannet}
        & 39.003 & 2.941 & 2.174 & 0.920
        & 38.488 & 4.496 & 3.698 & 0.937
        & 43.496 & 0.707 & 0.630 & 0.983 \\
        PanMamba~\cite{he2025pan}
        & 39.012 & 2.913 & 2.184 & 0.920
        & 37.356 & 4.625 & 4.277 & 0.929
        & 42.907 & 0.743 & 0.684 & 0.982 \\
        WFANet~\cite{huang2025wfanet}
        & 39.345 & 2.849 & 2.093 & \underline{0.922}
        & 38.822 & 4.392 & 3.556 & 0.940
        & 43.913 & 0.685 & 0.597 & \textbf{0.985} \\
        ARConv~\cite{wang2025arc}
        & 39.080 & 2.885 & 2.139 & 0.921
        & 38.610 & 4.430 & 3.633 & 0.939
        & 43.520 & 0.698 & 0.626 & 0.983 \\
        SGDiff~\cite{xing2025sgdiff}
        & 39.510 & 2.771 & 2.044 & \textbf{0.923}
        & 39.120 & 4.353 & 3.578 & 0.938
        & 44.020 & 0.689 & 0.616 & 0.984 \\
        ADLP-Net~\cite{wang2026adlp}
        & 33.687 & 3.279 & 2.147 & 0.918
        & 31.189 & \textbf{4.073} & 3.895 & 0.936
        & 41.227 & \underline{0.661} & \underline{0.582} & 0.982 \\
        ScaleFormer~\cite{cao2026scaleformer}
        & \underline{39.720} & \underline{2.742} & \underline{1.982} & 0.920
        & \underline{39.560} & 4.182 & \underline{3.206} & \underline{0.942}
        & \underline{44.110} & 0.667 & 0.589 & 0.984 \\
        \midrule
        \rowcolor{panwsrrow}
        \textbf{PanWSR}
        & \textbf{39.898} & \textbf{2.713} & \textbf{1.942} & 0.921
        & \textbf{39.778} & \underline{4.125} & \textbf{3.130} & \textbf{0.944}
        & \textbf{44.230} & \textbf{0.655} & \textbf{0.579} & \textbf{0.985} \\
        \bottomrule
    \end{tabular}}
\end{table*}

\begin{table*}[t]
    \centering
    \caption{Quantitative comparison on the WV3 full-resolution dataset. The best and second-best results are shown in bold and underlined, respectively.}
    \label{tab:fr_results}
    \scriptsize
    \setlength{\tabcolsep}{4.2pt}
    \renewcommand{\arraystretch}{0.95}
    \resizebox{0.92\textwidth}{!}{
    \begin{tabular}{lcccccccccc}
        \toprule
        Metric & FusionNet & U2Net & PanMamba & CANNet & WFANet &
        ARConv & SGDiff & ADLP-Net & ScaleFormer & \cellcolor{panwsrrow}\textbf{PanWSR} \\
        \midrule
        $D_{\lambda}^{(K)}\downarrow$
        & 0.024 & 0.020 & 0.018 & 0.020 & 0.017
        & 0.0146 & 0.0123 & \underline{0.0112} & 0.019 & \cellcolor{panwsrrow}\textbf{0.0100} \\
        $D_s\downarrow$
        & 0.036 & 0.028 & 0.053 & 0.030 & 0.027
        & 0.0279 & 0.0271 & \underline{0.0182} & 0.031 & \cellcolor{panwsrrow}\textbf{0.0160} \\
        HQNR$\uparrow$
        & 0.941 & 0.952 & 0.930 & 0.951 & 0.957
        & 0.9580 & 0.9609 & \underline{0.9708} & 0.955 & \cellcolor{panwsrrow}\textbf{0.9730} \\
        \bottomrule
    \end{tabular}}
\end{table*}

\subsection{Comparison with State-of-the-Art Methods}
\label{sec:comparison}

We compare PanWSR with representative methods from complementary
families.
Traditional baselines include MTF-GLP-FS \cite{aiazzi2006mtf},
BDSD-PC \cite{vivone2019bdsd}, and TV \cite{palsson2014tv}.
CNN-based competitors comprise PNN \cite{masi2016pansharpening},
PanNet \cite{yang2017pannet}, DiCNN \cite{he2019dicnn},
FusionNet \cite{deng2021fusionnet}, U2Net \cite{peng2023u2net},
and CANNet \cite{duan2024cannet}.
We further include the state-space model PanMamba
\cite{he2025pan}, the frequency-aware WFANet
\cite{huang2025wfanet}, adaptive convolution ARConv
\cite{wang2025arc}, diffusion-based SGDiff \cite{xing2025sgdiff},
ADLP-Net \cite{wang2026adlp}, and the cross-scale ScaleFormer
\cite{cao2026scaleformer}.
The benchmark spans hand-crafted injection, convolutional mapping,
state-space, frequency-aware, generative, and cross-scale fusion.

\subsubsection{Reduced-Resolution Quantitative Comparison}

Table~\ref{tab:rr_results} reports the RR results on three sensors.
PanWSR achieves the best or tied-best value on 10 of the 12 metrics.
On WV3, it reaches 39.898 dB and improves PSNR by 0.178 dB over
ScaleFormer.
It also reduces SAM and ERGAS by 1.06\% and 2.02\%, respectively,
relative to the strongest corresponding baselines.
Its Q8 of 0.921 remains close to the best value of 0.923.
On QB, PanWSR ranks first in PSNR, ERGAS, and Q4, improving PSNR by
0.218 dB and reducing ERGAS by 2.37\% over ScaleFormer.
Its SAM is second only to ADLP-Net.
On GF2, PanWSR improves PSNR by 0.120 dB over ScaleFormer and lowers
SAM and ERGAS by 0.91\% and 0.52\% relative to ADLP-Net.
It also ties the best Q4 value of 0.985.
Across both eight-band and four-band sensors, PanWSR consistently
leads PSNR and ERGAS.
Its small gaps in WV3 Q8 and QB SAM indicate balanced reconstruction
rather than optimization toward one criterion.
These cross-sensor results are consistent with the design of PanWSR:
FCSRC propagates structural context from coarse to fine, while LLFC
and DAHI regulate spectral correction and directional detail
injection.

\subsubsection{Full-Resolution Quantitative Comparison}

Table~\ref{tab:fr_results} presents the no-reference comparison on
original-resolution WV3 observations.
PanWSR obtains the lowest \(D_{\lambda}^{(K)}\) and \(D_s\), together
with the highest HQNR.
Compared with the second-best ADLP-Net, it reduces
\(D_{\lambda}^{(K)}\) from 0.0112 to 0.0100 and \(D_s\) from 0.0182
to 0.0160, corresponding to relative reductions of 10.71\% and
12.09\%.
HQNR increases from 0.9708 to 0.9730.
The simultaneous improvement of the two distortion indices indicates
that spatial enhancement is achieved without sacrificing inter-band
spectral consistency.
The agreement between reference-based RR evaluation and no-reference
full-resolution evaluation further shows that the gains are not
limited to synthesized degradation pairs.
Additional full-resolution qualitative comparisons are provided in
the technical supplementary material.

\begin{figure*}[t]
    \centering
    \includegraphics[width=\textwidth]{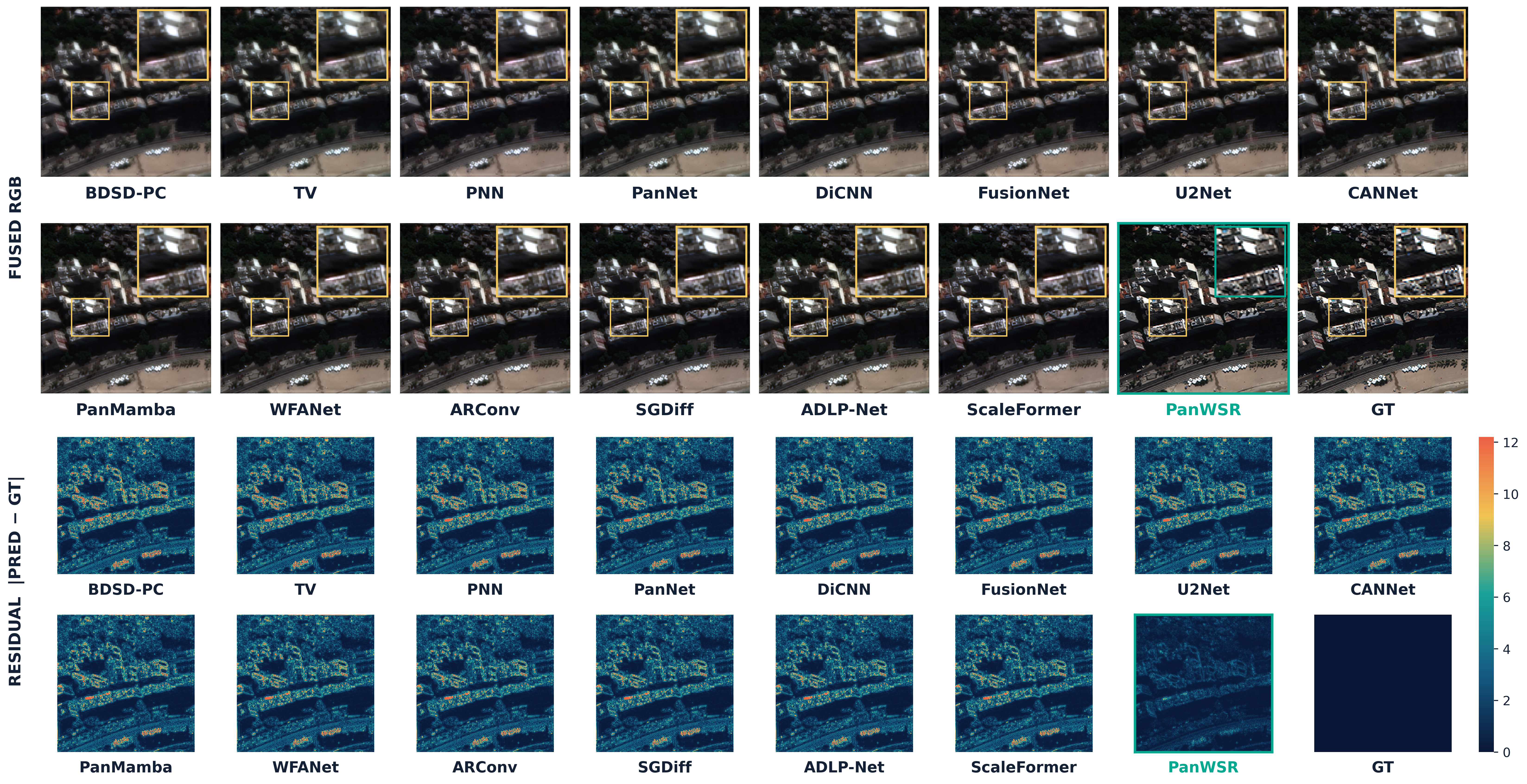}
    \caption[Reduced-resolution qualitative comparison on WV3.]{Reduced-resolution qualitative comparison on WV3.
    The upper part shows fused RGB images and enlarged regions, while
    the lower part visualizes absolute residuals
    \(\lvert\widehat{\mathbf{Y}}-\mathbf{Y}\rvert\) using a shared
    color scale.}
    \label{fig:rr_visual}
\end{figure*}

\subsubsection{Qualitative Comparison}

Figure~\ref{fig:rr_visual} compares fused images and full-reference
residual maps on a representative WV3 scene.
Traditional and early CNN methods exhibit varying degrees of blur
around roofs and road boundaries.
Several stronger networks recover sharper edges but retain visible
high-response residuals near dense structures.
PanWSR produces boundaries closer to the reference and a darker,
more spatially concentrated residual map.
Errors around adjacent rooftops and narrow structures are suppressed,
while homogeneous regions avoid visible color shifts and replicated
PAN textures.
This behavior agrees with DAHI, which injects directional details
selectively rather than uniformly, and LLFC, which anchors the
reconstruction to the MS spectral base.
Qualitative comparisons on original-resolution WV3 scenes are
included in the technical supplementary material.

\subsection{Ablation Studies and Discussion}
\label{sec:ablation}

\textbf{Component analysis}
Table~\ref{tab:ablation} evaluates the four key designs of PanWSR on
the WV3 reduced-resolution dataset.
Removing FCSRC causes the largest degradation: PSNR decreases by
2.963 dB, while SAM and ERGAS increase from 2.713 and 1.942 to 3.081
and 2.312, respectively.
This supports recurrent fusion for preserving structural context across scales.
Since FCSRC is removed as a whole, this comparison evaluates its
combined contribution rather than isolating parameter sharing or
frequency conditioning individually.
Removing local window attention produces the second-largest PSNR
drop of 2.174 dB and reduces Q8 from 0.921 to 0.908.
Therefore, regional dependencies provide information complementary
to the local depthwise-convolution branch in FCSRC.

The removal of DAHI decreases PSNR by 1.587 dB and increases SAM and
ERGAS to 2.867 and 2.083.
This supports direction-aware reconstruction of the
\(LH\), \(HL\), and \(HH\) bands under the evaluated configuration.
Without LLFC, PSNR decreases by 1.056 dB and both distortion metrics
worsen, demonstrating that level-wise residual correction helps
preserve the MS spectral base during wavelet reconstruction.
Every ablated variant is inferior to the complete model on all four
metrics, supporting complementary contributions from state updating,
regional interaction, and frequency-specific reconstruction.

\begin{table}[t]
    \centering
    \caption{Ablation study of key components on the WV3 reduced-resolution dataset.}
    \label{tab:ablation}
    \setlength{\tabcolsep}{3pt}
    \begin{tabular}{lcccc}
        \toprule
        Variant & PSNR$\uparrow$ & SAM$\downarrow$ &
        ERGAS$\downarrow$ & Q8$\uparrow$ \\
        \midrule
        w/o FCSRC
        & 36.935 & 3.081 & 2.312 & 0.901 \\
        w/o DAHI
        & 38.311 & 2.867 & 2.083 & 0.913 \\
        w/o LLFC
        & 38.842 & 2.794 & 2.015 & 0.917 \\
        w/o window attention
        & 37.724 & 2.956 & 2.174 & 0.908 \\
        \midrule
        \rowcolor{panwsrrow}
        \textbf{PanWSR}
        & \textbf{39.898}
        & \textbf{2.713}
        & \textbf{1.942}
        & \textbf{0.921} \\
        \bottomrule
    \end{tabular}
\end{table}

\begin{figure*}[!t]
    \centering
    \includegraphics[width=\textwidth]{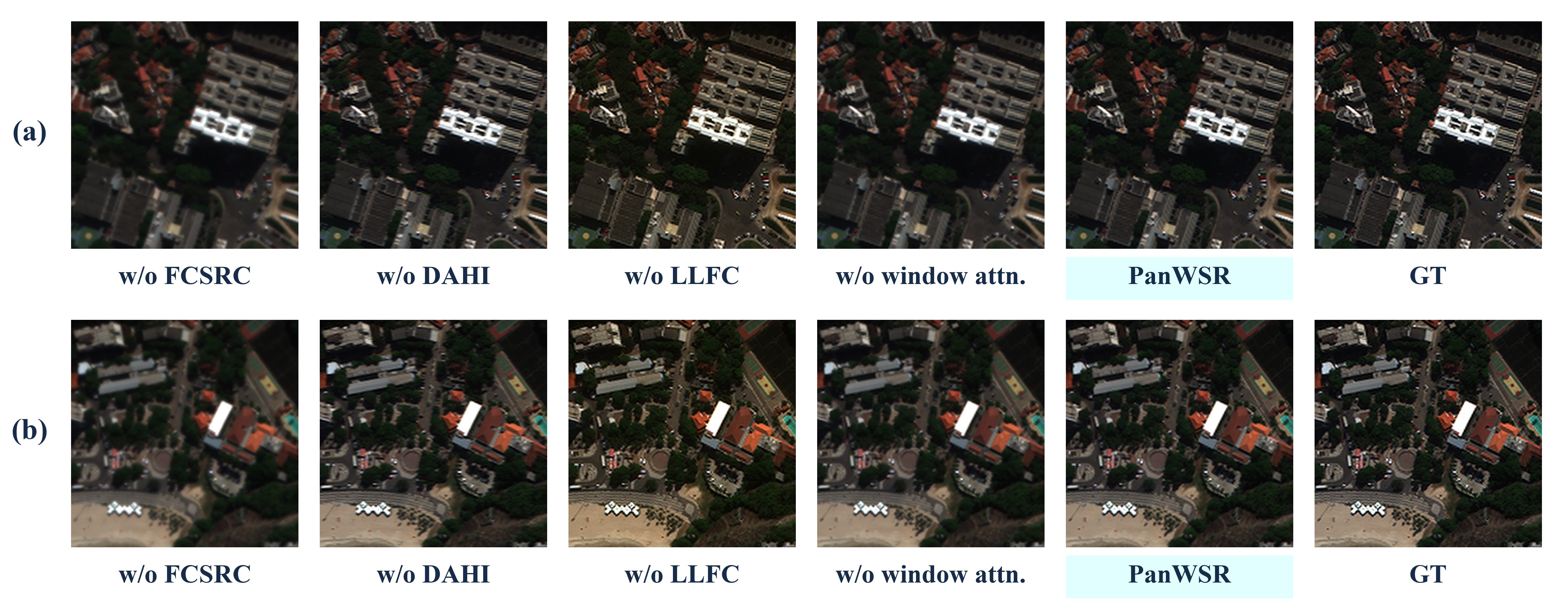}
    \caption{Qualitative component ablation on two WV3
    reduced-resolution regions. Columns show the variants without
    FCSRC, DAHI, LLFC, or window attention, followed by PanWSR and GT.
    Region (a) highlights repeated rooftop structures and narrow
    boundaries; region (b) includes buildings, roads, vegetation,
    and a beach.}
    \label{fig:ablation_visual}
\end{figure*}

\begin{figure}[!t]
    \centering
    \includegraphics[width=\columnwidth]{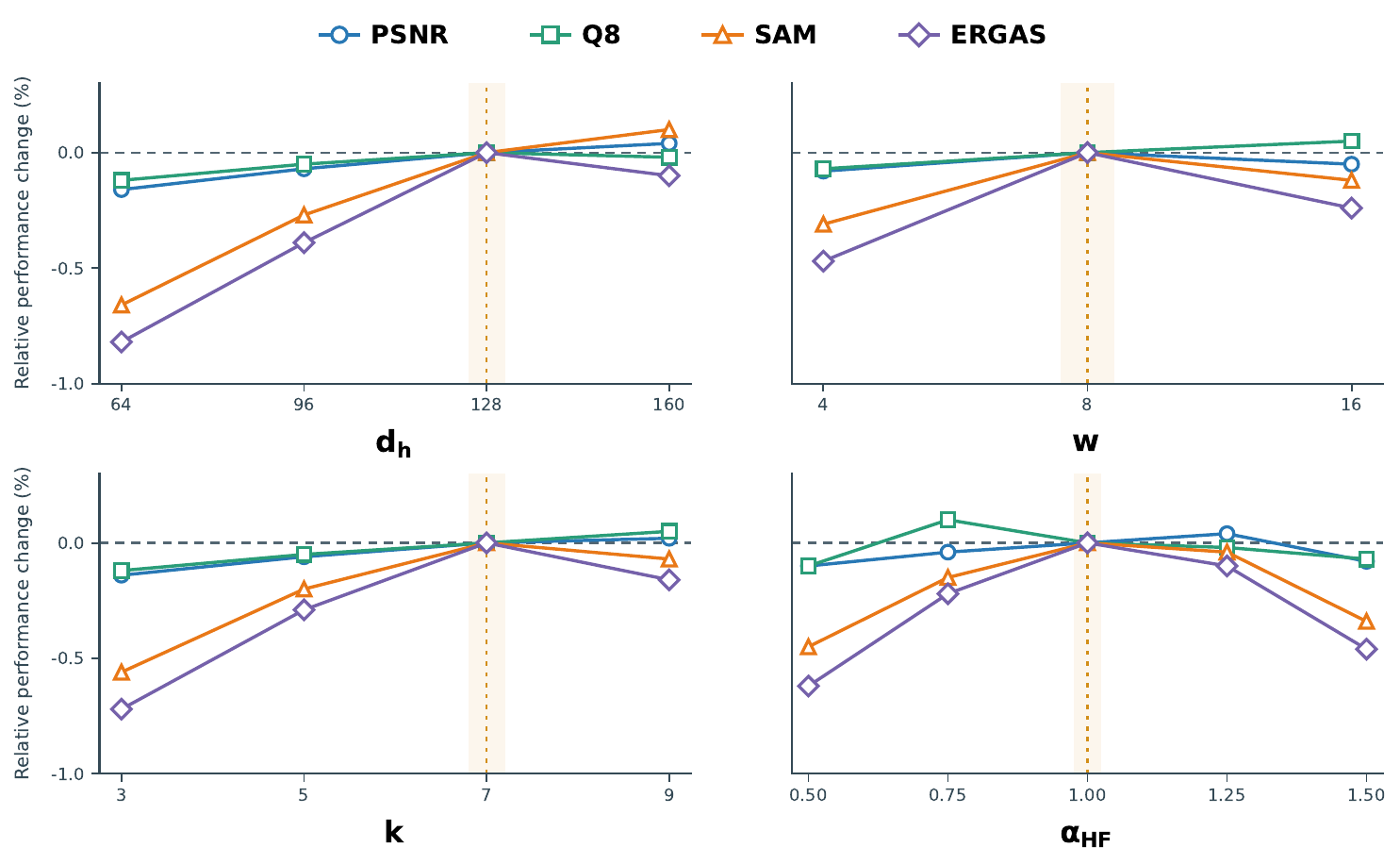}
    \caption{Hyperparameter sensitivity of PanWSR on the WV3
    reduced-resolution dataset. Dashed lines mark the adopted
    \(d_h\), \(w\), \(k\), and \(\alpha_{\mathrm{HF}}\) settings.}
    \label{fig:hyperparameter}
\end{figure}

\textbf{Qualitative Ablation Comparison}
Figure~\ref{fig:ablation_visual} complements
Table~\ref{tab:ablation} with two spatially aligned WV3 regions.
In region (a), removing FCSRC visibly smooths the repeated structures
on the large white rooftop and weakens the separation between
adjacent roof elements.
In region (b), the same variant blurs the narrow road, small
buildings, and beachfront structures.
Removing window attention produces similar, though less pronounced,
losses in fine texture and boundary definition.
These observations agree with their respective PSNR drops of
2.963 and 2.174 dB and Q8 reductions to 0.901 and 0.908.
They suggest that local detail recovery benefits from both recurrent
structural context and interactions within a wider neighborhood.

The frequency-specific ablations show distinct effects.
Without DAHI, scene layout remains, but rooftop edges and nearby
structures are less distinct than in PanWSR, especially in region (a).
This agrees with the 1.587 dB PSNR drop and ERGAS increase from
1.942 to 2.083.
Without LLFC, edges remain recognizable, but roof surfaces,
vegetation, and open ground show brightness and color shifts from GT,
especially in region (b).
The SAM increase from 2.713 to 2.794 supports low-frequency
correction for spectral preservation.
PanWSR better preserves roof patterns, narrow boundaries, and regional
color.

\textbf{Hyperparameter Sensitivity}
Figure~\ref{fig:hyperparameter} evaluates \(d_h\), \(w\), \(k\), and
\(\alpha_{\mathrm{HF}}\) with the other settings fixed.
We adopt \(d_h=128\), \(w=8\), \(k=7\), and
\(\alpha_{\mathrm{HF}}=1.0\).
Smaller \(d_h\) and \(k\) limit state capacity and local detail, while
larger values offer only metric-specific gains.
The chosen window provides regional context, and the injection scale
balances detail transfer against PAN dominance.
No neighboring configuration consistently improves all four metrics.

\section{Conclusion}
\label{sec:conclusion}

PanWSR combines scale-recurrent wavelet fusion with frequency-guided
reconstruction. FCSRC propagates structural context across scales,
while LLFC preserves the MS spectral base and DAHI selectively injects
directional PAN details. PanWSR achieves the best or tied-best results
on 10 of 12 reduced-resolution metrics across three datasets and the
highest HQNR on original-resolution WV3. Visual comparisons show
sharper boundaries and better color consistency. Ablations support
complementary effects on structure, directional detail, and spectral
fidelity. These findings support balanced spatial and spectral
reconstruction.

\clearpage

\section*{LLM Usage Statement}
Large language models were used as supporting tools for language refinement, reference searches and verification, related-work review, and code refinement.

{
    \small
    \bibliographystyle{ieeenat_fullname}
    \bibliography{main}
}

\clearpage
\appendix
\renewcommand*{\theHequation}{supp.\arabic{equation}}
\renewcommand*{\theHfigure}{supp.\arabic{figure}}
\renewcommand*{\theHtable}{supp.\arabic{table}}
\setcounter{equation}{0}
\setcounter{figure}{0}
\setcounter{table}{0}

\renewcommand{\theequation}{S\arabic{equation}}
\renewcommand{\thefigure}{S\arabic{figure}}
\renewcommand{\thetable}{S\arabic{table}}

\section{Supplementary Technical Details}
\label{sec:supplementary_details}

This section expands the modules summarized in Sec.~3 of the main paper.
All equations below describe the deterministic PanWSR configuration used
for the reported experiments. Experimental branches that are present in the
research code but disabled in the final configuration are not included.
We use \(s\in\{c,f\}\) for the coarse and fine stages, respectively.
Convolution, PReLU activation, element-wise multiplication, concatenation,
and spatial resizing are denoted by \(\mathcal C\), \(\delta\),
\(\odot\), \([\cdot,\cdot]\), and \(\mathcal I\). Superscripts
\(LL,LH,HL,HH\) identify the four Haar wavelet bands.

\subsection{Feature Encoding and Tensor Organization}
\label{sec:supp_encoding}

Let \(\mathbf P\in\mathbb R^{1\times H\times W}\),
\(\mathbf M\in\mathbb R^{C\times h\times w}\), and
\(\mathbf M^{\mathrm{LMS}}\in\mathbb R^{C\times H\times W}\)
denote the PAN, LRMS, and interpolated MS observations, with
\(H=4h\) and \(W=4w\). The LRMS branch begins with a \(3\times3\)
convolution that predicts \(16C\) channels, followed by a \(4\times\)
PixelShuffle operation. Its output is added to the interpolated MS image:
\begin{equation}
 \mathbf M^{\mathrm{up}}
 =\delta\!\left(
 \operatorname{PS}_{4}\big(\mathcal C_{3\times3}(\mathbf M)\big)
 +\mathbf M^{\mathrm{LMS}}\right).
 \label{eq:supp_ms_up}
\end{equation}
The convolution before PixelShuffle is zero-initialized in the final
training configuration. Consequently, the network initially follows the
interpolated MS observation and gradually learns only the missing
high-resolution correction. This initialization is useful because the
spectral content of \(\mathbf M^{\mathrm{LMS}}\) is already reliable,
whereas the PAN information should be introduced selectively.

Separate shallow encoders map the inputs to a common feature width of 32:
\begin{equation}
 \mathbf F_P=\mathcal E_P(\mathbf P),\qquad
 \mathbf F_M^h=\mathcal E_M(\mathbf M^{\mathrm{up}}),\qquad
 \mathbf F_M^l=\mathcal E_l(\mathbf M).
 \label{eq:supp_shallow}
\end{equation}
The PAN and MS encoders use \(5\times5\) and \(3\times3\) convolutions
with a PReLU between them. The LRMS encoder has the same output width but
operates at the native LRMS resolution. Table~\ref{tab:supp_shapes}
summarizes the spatial organization. The recurrent state is maintained at
the resolution of the wavelet bands rather than at the reconstructed output
resolution. This distinction explains why the coarse state must be
upsampled before it initializes the fine stage.

\begin{table*}[t]
 \centering
 \caption{Tensor organization of the two-stage PanWSR schedule. \(C_f=32\)
 denotes the shallow feature width and \(d_h=128\) denotes the hidden-state
 width. The listed dimensions exclude the batch axis.}
 \label{tab:supp_shapes}
 \setlength{\tabcolsep}{5.2pt}
 \begin{tabular}{lcccccc}
  \toprule
  Stage & PAN input & MS input & Back context & Wavelet bands &
  Hidden state & Stage output \\
  \midrule
  Coarse \(c\) &
  \(C_f\times\frac H2\times\frac W2\) &
  \(C_f\times\frac H4\times\frac W4\) &
  \(C_f\times\frac H4\times\frac W4\) &
  \(C_f\times\frac H4\times\frac W4\) &
  \(d_h\times\frac H4\times\frac W4\) &
  \(C_f\times\frac H2\times\frac W2\) \\
  Fine \(f\) &
  \(C_f\times H\times W\) &
  \(C_f\times\frac H2\times\frac W2\) &
  \(C_f\times\frac H2\times\frac W2\) &
  \(C_f\times\frac H2\times\frac W2\) &
  \(d_h\times\frac H2\times\frac W2\) &
  \(C_f\times H\times W\) \\
  \bottomrule
 \end{tabular}
\end{table*}

\subsection{Haar Frequency Decomposition}
\label{sec:supp_haar}

PanWSR applies Haar DWT only to the PAN feature. This choice preserves the
MS stream as a direct spectral reference instead of forcing every
multispectral channel into PAN-oriented directional bands. For
reproducibility, the fixed analysis filters used by the implementation are
\begin{equation}
\begin{aligned}
 \mathbf K_{LL}&=\tfrac14
 \begin{bmatrix}1&1\\1&1\end{bmatrix},&
 \mathbf K_{LH}&=\tfrac14
 \begin{bmatrix}1&1\\-1&-1\end{bmatrix},\\
 \mathbf K_{HL}&=\tfrac14
 \begin{bmatrix}1&-1\\1&-1\end{bmatrix},&
 \mathbf K_{HH}&=\tfrac14
 \begin{bmatrix}1&-1\\-1&1\end{bmatrix}.
\end{aligned}
\label{eq:supp_haar_filters}
\end{equation}
Depthwise convolution with stride two produces
\begin{equation}
 \mathbf P_s^d
 =\mathbf P_s * \mathbf K_d,\qquad
 d\in\{LL,LH,HL,HH\},
 \label{eq:supp_dwt}
\end{equation}
where every feature channel is decomposed independently. The synthesis
filters use the corresponding unscaled sign patterns and are implemented
by grouped transposed convolution with stride two. The resulting transform
is differentiable with respect to its input but contains no trainable
wavelet coefficients. It therefore provides a fixed physical partition of
the low-frequency structure and three directional detail components
\cite{mallat1989theory,daubechies1992ten}.

\subsection{Coarse-to-Fine State Evolution}
\label{sec:supp_schedule}

Conventional multistage fusion commonly produces an intermediate feature
at one resolution and forwards that feature to the next stage. PanWSR
additionally forwards a hidden state that records the update history of the
shared recurrent rule. The complete schedule is
\begin{equation}
\left\{
\begin{aligned}
 (\mathbf O_c,\mathbf h_c)
 &=\mathcal S_c\!\left(
 \mathcal D_2(\mathbf F_P),
 \mathcal D_4(\mathbf F_M^h),
 \mathbf F_M^l,\mathbf 0\right),\\
 (\mathbf O_f,\mathbf h_f)
 &=\mathcal S_f\!\left(
 \mathbf F_P,\mathcal D_2(\mathbf F_M^h),
 \mathbf O_c,\mathcal U_2(\mathbf h_c)\right).
\end{aligned}
\right.
\label{eq:supp_schedule}
\end{equation}
Here, \(\mathcal D_k\) is average pooling with stride \(k\), while
\(\mathcal U_2\) is a \(4\times4\) transposed convolution with stride two
followed by PReLU. At the coarse stage, the hidden state is initialized
to zero. The reported model is deterministic and does not use stochastic
state sampling; \(\mathbf h_s\) is its only data-dependent recurrent memory.

The two transferred quantities have different functions.
\(\mathbf O_c\) is an observable reconstruction context obtained after
subband reconstruction and inverse DWT. In contrast, \(\mathbf h_c\)
stores the latent update history before image-space reconstruction.
Forwarding both prevents the fine stage from having to infer coarse
structure again from a single feature tensor. The state pathway is shared,
whereas the stage-specific value and high-frequency branches can adapt to
the different roles of coarse structural estimation and fine detail
recovery.

\subsection{MS-Oriented Fusion Reference}
\label{sec:supp_value}

Within a generic stage, the PAN-\(LL\) component, current MS feature, and
back context are aligned to the wavelet-band resolution. The PAN-\(LL\)
feature is first projected to the MS feature width. The back context is
processed by a lightweight spatial FFN. The three inputs are then combined
by two learnable scalars:
\begin{equation}
 \mathbf V_s=
 \mathcal R_s^v\!\left(
 a_s\,\pi_s^{LL}(\mathbf P_s^{LL})
 +b_s\,\mathbf L_s
 +(1-a_s-b_s)\,\mathcal T_s(\mathbf B_s)
 \right).
 \label{eq:supp_value}
\end{equation}
\(\mathcal R_s^v\) denotes local residual refinement and
\(\mathcal T_s\) denotes the back-context FFN. Both \(a_s\) and \(b_s\)
are initialized to \(0.33\), giving the three sources nearly equal
contributions at the beginning of training. They are not constrained by a
softmax; the residual refinement can therefore adjust both their magnitude
and their local interaction.

The reference \(\mathbf V_s\) is reused in the state observation, the
frequency condition, LLFC, and all three DAHI branches. This repeated use
is deliberate. It gives every frequency-dependent decision access to the
same MS-oriented reference and discourages the PAN bands from defining the
reconstruction independently. The value branches are not shared between
the two stages because their inputs describe different spatial scales and
different back contexts.

\subsection{Complete FCSRC Formulation}
\label{sec:supp_fcsrc}

FCSRC extends a spatial ConvGRU \cite{cho2014gru} by separating the
information that forms the state observation from the information that
controls the recurrent gates. The low-frequency PAN structure and MS
reference form the observation:
\begin{equation}
 \mathbf o_s=
 \left[
 \pi_p(\mathbf P_s^{LL}),
 \pi_m(\mathbf V_s)
 \right],
 \label{eq:supp_observation}
\end{equation}
where each projection consists of a \(1\times1\) convolution followed by
PReLU and produces \(d_h/2\) channels. Their concatenation therefore has
\(d_h\) channels.

The frequency condition uses the three directional PAN bands together
with repeated copies of the MS reference:
\begin{equation}
\begin{aligned}
 \mathbf q_s
 &=
 [\mathbf P_s^{LH},\mathbf P_s^{HL},\mathbf P_s^{HH},
   \mathbf V_s,\mathbf V_s,\mathbf V_s],\\
 [\Delta\mathbf r_s,\Delta\mathbf u_s]
 &=\mathcal G_\theta(\mathbf q_s).
\end{aligned}
\label{eq:supp_frequency_condition}
\end{equation}
\(\mathcal G_\theta\) contains a \(1\times1\) convolution, GELU, and a
second \(1\times1\) convolution that predicts \(2d_h\) channels. The last
convolution is zero-initialized. Thus, FCSRC begins as an ordinary
observation-driven ConvGRU and learns directional modulation only when it
reduces the reconstruction objective.

Let \(\mathbf h_s^0\) be the initial state of stage \(s\).
The frequency-conditioned reset and update gates are
\begin{equation}
\left\{
\begin{aligned}
 \mathbf r_s&=\sigma\!\left(
 \mathcal H_r([\mathbf o_s,\mathbf h_s^0])
 +\Delta\mathbf r_s\right),\\
 \mathbf u_s&=\sigma\!\left(
 \mathcal H_u([\mathbf o_s,\mathbf h_s^0])
 +\Delta\mathbf u_s\right),\\
 \mathbf n_s&=\tanh\!\left(
 \mathcal H_n([\mathbf o_s,\mathbf r_s\odot\mathbf h_s^0])
 \right),\\
 \mathbf h_s&=(1-\mathbf u_s)\odot\mathbf h_s^0
 +\mathbf u_s\odot\mathbf n_s .
\end{aligned}
\right.
\label{eq:supp_gru}
\end{equation}
The condition modifies only the reset and update logits. It does not
replace the observation or enter the candidate state through a separate
direct-injection path. Consequently, directional PAN details determine
what should be retained and updated, while the low-frequency/MS
observation determines the content represented by the state.

\subsubsection{Hybrid Recurrent Operator}
\label{sec:supp_hybrid_operator}

Each of \(\mathcal H_r\), \(\mathcal H_u\), and \(\mathcal H_n\) has its
own parameters but follows the same hybrid design:
\begin{equation}
 \mathcal H(x)=\mathcal C_{\mathrm{loc}}(x)
 +\gamma\,\mathcal C_{\mathrm{proj}}
 \big(\operatorname{WAttn}(x)\big).
 \label{eq:supp_hybrid}
\end{equation}
The local branch applies a \(7\times7\) depthwise convolution, channel-wise
PReLU, and a \(1\times1\) projection. The attention branch uses
\(1\times1\) projections to generate query, key, and value tensors. The
learnable scalar \(\gamma\) is initialized to zero. Early optimization is
therefore governed by the stable local branch; regional interaction is
introduced gradually as \(\gamma\) moves away from zero.

For an \(8\times8\) window containing \(T=64\) tokens, the attention in
head \(j\) is
\begin{equation}
 \operatorname{Attn}_j(\mathbf X)
 =\operatorname{Softmax}\!\left(
 \frac{\mathbf Q_j\mathbf K_j^\top}{\sqrt{d_j}}
 \right)\mathbf V_j,
 \label{eq:supp_attention}
\end{equation}
and the four heads are concatenated and projected. If the feature size is
not divisible by eight, replicate padding is applied to the bottom and
right boundaries before window partition and removed after window
reassembly. The adopted configuration uses neither shifted windows nor a
relative-position bias. Its spatial complexity is
\(\mathcal O(HW\,w^2)\) for window width \(w\), compared with
\(\mathcal O((HW)^2)\) for full-image attention
\cite{liu2021swin}. The complete recurrent cell is shared across scales,
so the local and regional update semantics remain consistent even though
the input resolution changes.

\subsection{Level-Wise Low-Frequency Correction}
\label{sec:supp_llfc}

The recurrent state is decoded before inverse wavelet reconstruction. In
the deterministic configuration, a two-layer spatial decoder maps
\(\mathbf h_s\) to the MS feature width, and an observation gate controls
its contribution:
\begin{equation}
\begin{aligned}
 \mathbf D_s&=\mathcal D_h(\mathbf h_s),\qquad
 \mathbf g_s=\sigma(\mathcal C_{1\times1}(\mathbf o_s)),\\
 \overline{\mathbf F}_s^{LL}
 &=\mathbf V_s+\mathbf g_s\odot\mathbf D_s .
\end{aligned}
\label{eq:supp_ll_decode}
\end{equation}
This form preserves an explicit residual path from \(\mathbf V_s\).
The recurrent state contributes only through the bounded gate
\(\mathbf g_s\), which reduces the risk that a strong structural response
overwrites the MS low-frequency base.

LLFC then predicts a stage-level correction:
\begin{equation}
\begin{aligned}
 \Delta\mathbf F_s^{LL}
 &=\mathcal L_{\theta_L}\!\left(
 [\overline{\mathbf F}_s^{LL},
  \mathbf V_s,\mathbf P_s^{LL}]\right),\\
 \widetilde{\mathbf F}_s^{LL}
 &=\overline{\mathbf F}_s^{LL}
 +\Delta\mathbf F_s^{LL}.
\end{aligned}
\label{eq:supp_llfc}
\end{equation}
\(\mathcal L_{\theta_L}\) uses a \(1\times1\) projection, PReLU, a
\(3\times3\) depthwise convolution, another PReLU, and a final
\(1\times1\) projection. The last projection is zero-initialized, so LLFC
is initially an identity mapping. Because LLFC is contained inside the
shared state-fusion module, its parameters are reused at both scales. The
same correction rule is therefore applied to a coarse structural estimate
and to its fine-scale refinement.

\subsection{Direction-Aware High-Frequency Injection}
\label{sec:supp_dahi}

DAHI keeps the three PAN directions separate. Each band is projected to the
MS feature width:
\begin{equation}
 \overline{\mathbf P}_s^d=\pi_s^d(\mathbf P_s^d),
 \qquad d\in\mathcal D=\{LH,HL,HH\}.
 \label{eq:supp_hf_projection}
\end{equation}
The input shared by the three gate predictors is
\begin{equation}
 \mathbf z_s^{\mathrm{HF}}=
 [\widetilde{\mathbf F}_s^{LL},\mathbf V_s,
 \overline{\mathbf P}_s^{LH},
 \overline{\mathbf P}_s^{HL},
 \overline{\mathbf P}_s^{HH}],
 \label{eq:supp_hf_context}
\end{equation}
where constant channels in the deterministic implementation are absorbed
into the predictor biases. Three independent \(1\times1\)
convolution--sigmoid heads produce direction-specific gates:
\begin{equation}
\left\{
\begin{aligned}
 \boldsymbol\alpha_s^{LH}&=\sigma(\mathcal C_s^{LH}
 (\mathbf z_s^{\mathrm{HF}})),\\
 \boldsymbol\alpha_s^{HL}&=\sigma(\mathcal C_s^{HL}
 (\mathbf z_s^{\mathrm{HF}})),\\
 \boldsymbol\alpha_s^{HH}&=\sigma(\mathcal C_s^{HH}
 (\mathbf z_s^{\mathrm{HF}})).
\end{aligned}
\right.
\label{eq:supp_dahi_gates}
\end{equation}
All three predictors observe all directions, allowing a gate to suppress
an isolated response that is inconsistent with the other bands. Their
parameters remain separate, since horizontal, vertical, and diagonal
structures need not receive the same injection weight.

The reconstructed high-frequency bands are
\begin{equation}
 \widetilde{\mathbf F}_s^d
 =\mathbf V_s+
 \alpha_{\mathrm{HF}}\,
 \boldsymbol\alpha_s^d\odot\overline{\mathbf P}_s^d,
 \qquad d\in\mathcal D,
 \label{eq:supp_dahi_output}
\end{equation}
with \(\alpha_{\mathrm{HF}}=1\) in the adopted configuration.
The reference term \(\mathbf V_s\) ensures that every reconstructed band
remains conditioned on the MS stream. Unlike direct detail injection,
Eq.~\eqref{eq:supp_dahi_output} allows the injected response to vary over
spatial location, channel, direction, and stage.

\subsection{Inverse Wavelet and Auxiliary Detail Paths}
\label{sec:supp_stage_output}

The LLFC and DAHI outputs are concatenated in fixed band order and
reconstructed by inverse DWT:
\begin{equation}
 \mathbf Q_s=\operatorname{IDWT}\!\left(
 [\widetilde{\mathbf F}_s^{LL},
  \widetilde{\mathbf F}_s^{LH},
  \widetilde{\mathbf F}_s^{HL},
  \widetilde{\mathbf F}_s^{HH}]
 \right).
 \label{eq:supp_idwt}
\end{equation}
In parallel, the original PAN subbands pass through four independent
depthwise-convolution blocks. Their outputs are recombined by IDWT,
refined by a residual block, and projected to the MS feature width:
\begin{equation}
 \mathbf D_s^P=\mathcal T_s^P\!\left(
 \mathcal R_s^P\!\left(
 \operatorname{IDWT}
 ([\operatorname{DWC}_s^d(\mathbf P_s^d)]_{d})
 \right)\right).
 \label{eq:supp_pan_detail}
\end{equation}
This auxiliary route preserves a short path for local PAN details. It does
not carry recurrent memory and is not shared between stages. The stage
output becomes
\begin{equation}
 \mathbf O_s=\mathcal R_s^O\!\left(
 \mathbf D_s^P+\mathcal T_s^V(\mathbf Q_s)\right).
 \label{eq:supp_stage_output}
\end{equation}
At \(s=c\), \(\mathbf O_c\) becomes the back context of the fine stage.
At \(s=f\), \(\mathbf O_f\) is forwarded to the final reconstruction head.
Equations~\eqref{eq:supp_schedule}--\eqref{eq:supp_stage_output} therefore
form a closed state-evolution loop: the coarse state guides the fine
update, while the coarse output supplies an explicit reconstruction
context.

\subsection{Final Fusion and Residual Reconstruction}
\label{sec:supp_final}

The final head combines the full-resolution PAN feature, high-resolution
MS feature, and transformed fine-stage output:
\begin{equation}
\begin{aligned}
 \mathbf F_{\mathrm{mix}}
 =&\,a_o\,\pi_o(\mathbf F_P)+b_o\,\mathbf F_M^h\\
 &+(1-a_o-b_o)\,\mathcal T_o(\mathbf O_f),\\
 \mathbf F_{\mathrm{out}}
 =&\,\mathcal R_o(\mathbf F_{\mathrm{mix}}),
\end{aligned}
\label{eq:supp_final_mix}
\end{equation}
where \(a_o\) and \(b_o\) are initialized to \(0.33\). A channel-reduction
head maps the 32-channel feature to the number of sensor bands. The final
prediction is
\begin{equation}
 \widehat{\mathbf Y}
 =\phi\!\left(
 \mathbf M^{\mathrm{up}}
 +\rho\,\mathcal C_{\mathrm{red}}
 (\mathbf F_{\mathrm{out}})
 \right),
 \label{eq:supp_final_output}
\end{equation}
where \(\rho\) is learnable and initialized to zero. Together with the
zero-initialized LRMS upsampling convolution, this makes the initial
network close to the LMS spectral baseline. Training progressively
activates both the learned LRMS correction and the fused PAN residual.

PanWSR is optimized using the mean \(\ell_1\) reconstruction loss:
\begin{equation}
 \mathcal L_{\mathrm{rec}}
 =\frac1N\sum_{i=1}^{N}
 \left\|\widehat{\mathbf Y}_i-\mathbf Y_i\right\|_1.
 \label{eq:supp_loss}
\end{equation}
No auxiliary frequency, adversarial, perceptual, or stochastic-state loss
is used in the reported model. This keeps the optimization target aligned
with deterministic HRMS reconstruction.

\subsection{Parameter Sharing and Initialization}
\label{sec:supp_sharing}

Table~\ref{tab:supp_sharing} distinguishes shared recurrent components
from stage-specific reconstruction components. The implementation shares
the complete state-fusion module by assigning the same module instance to
the coarse and fine stages. Therefore, the state projections, recurrent
operators, frequency modulator, state decoder, observation gate, and LLFC
contain one common parameter set. DWT and IDWT themselves are fixed
operators, but the learnable value, high-frequency, PAN-detail, and output
branches are independently parameterized at the two stages.

\begin{table*}[t]
 \centering
 \caption{Parameter ownership and initialization in the reported PanWSR
 configuration. ``Shared'' means that the same trainable module instance is
 reused by the coarse and fine stages.}
 \label{tab:supp_sharing}
 \setlength{\tabcolsep}{5.2pt}
 \begin{tabular}{p{0.24\textwidth}p{0.14\textwidth}p{0.23\textwidth}p{0.29\textwidth}}
  \toprule
  Component & Ownership & Main operation & Initialization or role \\
  \midrule
  State projections and FCSRC &
  Shared &
  \(1\times1\) projections and three hybrid ConvGRU operators &
  Learns one recurrent update rule for both scales \\
  Frequency gate modulator &
  Shared &
  \(1\times1\)--GELU--\(1\times1\) &
  Last layer is zero-initialized \\
  Local window-attention residual &
  Shared &
  Four-head \(8\times8\) attention &
  Residual scale \(\gamma=0\) initially \\
  Hidden-state decoder and LLFC &
  Shared &
  State decoding, observation gate, depthwise LL correction &
  Final LLFC projection is zero-initialized \\
  Value reference branch &
  Stage-specific &
  Weighted PAN-\(LL\)/MS/context fusion &
  \(a_s=b_s=0.33\) initially \\
  DAHI and PAN-detail path &
  Stage-specific &
  Three directional gates and auxiliary IDWT route &
  Adapts detail injection to each reconstruction scale \\
  Final fusion and output residual &
  Global &
  Three-way weighted fusion and channel reduction &
  \(a_o=b_o=0.33\), residual scale \(\rho=0\) initially \\
  \bottomrule
 \end{tabular}
\end{table*}

The zero-initialized residuals serve different but complementary purposes.
The frequency modulator begins without perturbing the ConvGRU gates. The
attention branch begins without perturbing the local operator. LLFC begins
without changing the recurrently decoded low-frequency estimate. Finally,
the output residual begins from the MS baseline. None of these modules is
permanently suppressed; each can move away from zero through
back-propagation once a useful correction is identified.

\section{Additional Experimental Results}
\label{sec:supp_experiments}

\subsection{Reproducibility and Inference Details}
\label{sec:supp_reproducibility}

Table~\ref{tab:supp_configuration} consolidates the configuration used in
the main experiments. Images are converted to 32-bit floating point and
normalized by the sensor-specific dynamic range. The data are kept in
channel-first format, and identical geometric transforms are applied to
PAN, LRMS, LMS, and reference HRMS samples whenever augmentation is used.
Random rotation by multiples of \(90^\circ\) and horizontal reflection do
not mix spectral channels.

\begin{table}[t]
 \centering
 \caption{Training and model configuration used for PanWSR.}
 \label{tab:supp_configuration}
 \setlength{\tabcolsep}{5pt}
 \begin{tabular}{lc}
  \toprule
  Setting & Value \\
  \midrule
  Feature width & 32 \\
  Hidden-state width \(d_h\) & 128 \\
  DWT/IDWT & Fixed Haar \\
  Recurrent kernel \(k\) & \(7\times7\) \\
  Attention window \(w\) & \(8\times8\) \\
  Attention heads & 4 \\
  HF injection scale & 1.0 \\
  Epochs & 240 \\
  Batch size & 32 \\
  Optimizer & AdamW \\
  Initial learning rate & \(9\times10^{-4}\) \\
  Final learning rate & \(10^{-7}\) \\
  Weight decay & \(10^{-8}\) \\
  Gradient-norm limit & 1.0 \\
  Random seed & 1 \\
  \bottomrule
 \end{tabular}
\end{table}

AdamW uses \((\beta_1,\beta_2)=(0.9,0.999)\). A cosine schedule updates
the learning rate after every epoch and clips it at \(10^{-7}\).
TF32 and cuDNN benchmarking are disabled in the deterministic training
setup. Validation is performed periodically, and the checkpoint is
selected using the joint behavior of PSNR, SAM, ERGAS, and Q rather than a
single spectral or spatial index.

For large observations, the evaluation implementation supports tiled
inference. A \(64\times64\) PAN/LMS center region is evaluated with an
eight-pixel reflected context on every side. The LRMS tile and context are
scaled consistently by the \(4\times\) resolution ratio. Only the central
prediction is retained, and adjacent tiles are assembled without blending
overlap. Reflect padding is also used at the external image boundary. This
procedure bounds memory use while preserving the same network and learned
parameters used for patch training.

\subsection{Evaluation Protocols and Metric Definitions}
\label{sec:supp_metrics}

The reduced-resolution data follow Wald's protocol
\cite{wald1997fusion}. The PAN, LRMS, and LMS observations are generated
at a scale ratio of four so that the original multispectral image can serve
as the HRMS reference. The experiments use the standard PanCollection
splits and evaluation conventions \cite{vivone2021benchmark,deng2022benchmark}.
For a prediction \(\widehat{\mathbf Y}\) and reference \(\mathbf Y\), PSNR
is computed from the band-averaged mean squared error:
\begin{equation}
 \operatorname{PSNR}
 =10\log_{10}\frac{L^2}{
 \frac{1}{CHW}\|\widehat{\mathbf Y}-\mathbf Y\|_2^2},
 \label{eq:supp_psnr}
\end{equation}
where \(L\) is the sensor dynamic range. SAM measures the mean angular
deviation between spectral vectors in degrees:
\begin{equation}
 \operatorname{SAM}
 =\frac{180}{\pi HW}\sum_{p}
 \arccos\!\left(
 \frac{\langle\widehat{\mathbf y}_p,\mathbf y_p\rangle}
 {\|\widehat{\mathbf y}_p\|_2\|\mathbf y_p\|_2+\epsilon}
 \right).
 \label{eq:supp_sam}
\end{equation}
ERGAS aggregates normalized per-band root mean squared errors:
\begin{equation}
 \operatorname{ERGAS}
 =\frac{100}{r}
 \sqrt{\frac1C\sum_{b=1}^{C}
 \left(\frac{\operatorname{RMSE}_b}{\mu_b}\right)^2},
 \label{eq:supp_ergas}
\end{equation}
where \(r=4\) and \(\mu_b\) is the reference mean of band \(b\). Q4 and Q8
are the four- and eight-band extensions of the universal image quality
index and jointly measure spatial--spectral agreement. Higher PSNR and
Q4/Q8 are preferred, whereas lower SAM and ERGAS indicate better
reconstruction.

At original resolution, a reference HRMS image is unavailable. We
therefore follow the no-reference protocol and report spectral distortion
\(D_\lambda^{(K)}\), spatial distortion \(D_s\), and HQNR
\cite{vivone2021benchmark}:
\begin{equation}
 \operatorname{HQNR}
 =(1-D_\lambda^{(K)})^\alpha(1-D_s)^\beta,
 \qquad \alpha=\beta=1.
 \label{eq:supp_hqnr}
\end{equation}
Lower \(D_\lambda^{(K)}\) and \(D_s\), and higher HQNR, are preferred.
Percentage improvements stated in the main paper are relative changes
rather than absolute differences. For a lower-is-better metric \(m\), the
reported reduction is
\begin{equation}
 \operatorname{Reduction}(m)
 =\frac{m_{\mathrm{base}}-m_{\mathrm{PanWSR}}}
 {m_{\mathrm{base}}}\times100\%.
 \label{eq:supp_relative}
\end{equation}

\subsection{Full-Resolution Qualitative Comparison}
\label{sec:supp_full_resolution}

\begin{figure*}[t]
 \centering
 \includegraphics[width=\textwidth]{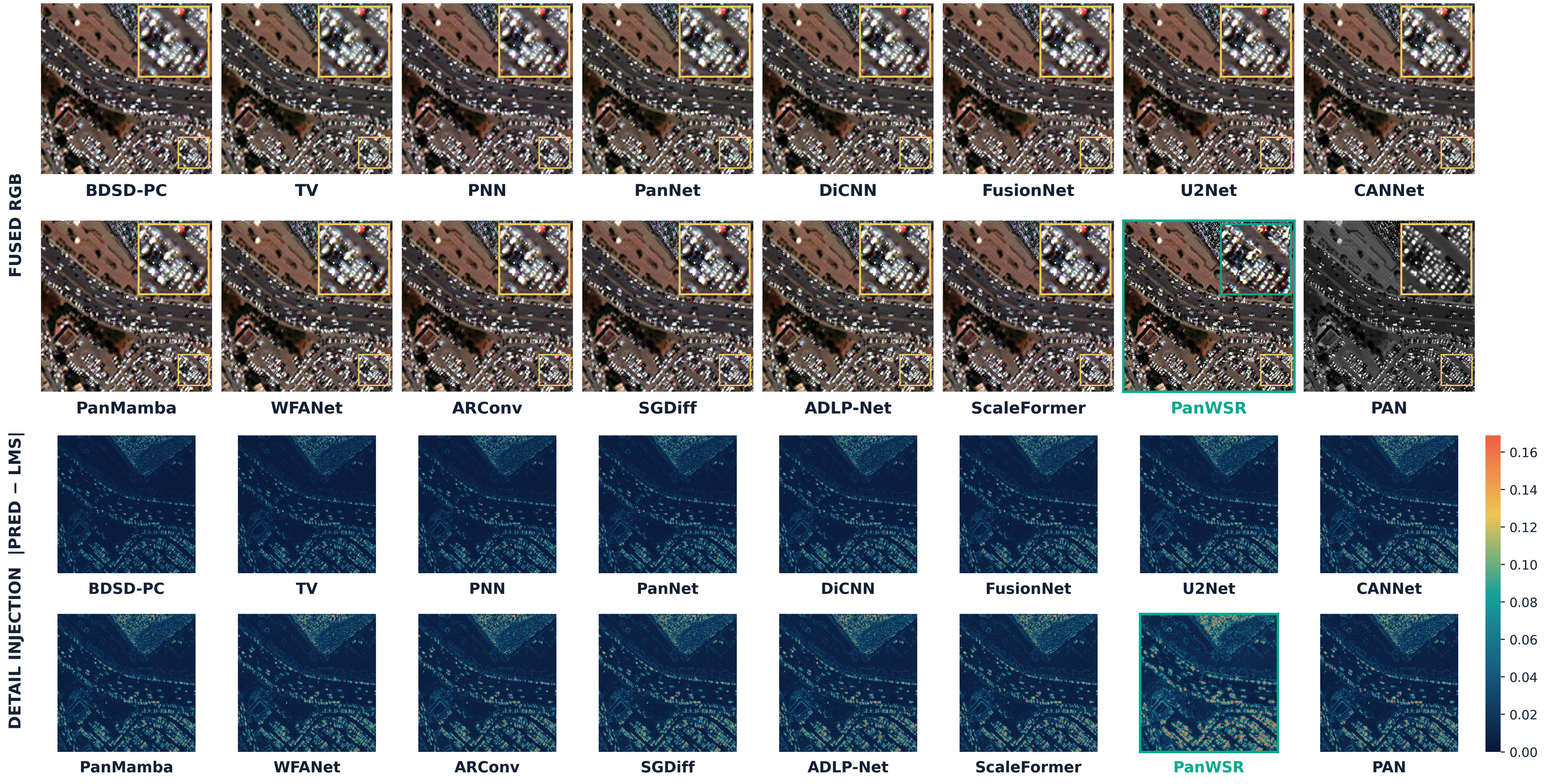}
 \caption{Full-resolution qualitative comparison on a representative WV3
 scene. The upper half shows fused RGB images and enlarged regions. The
 lower half visualizes the injected detail magnitude
 \(\lvert\widehat{\mathbf Y}-\mathbf M^{\mathrm{LMS}}\rvert\) using a
 shared color scale. The PAN image is provided as the spatial observation;
 a reference HRMS image is unavailable under this protocol.}
 \label{fig:supp_full_visual}
\end{figure*}

Figure~\ref{fig:supp_full_visual} supplies the full-resolution
visualization referenced in Sec.~4.2 of the main paper. The scene contains
dense vehicles, road markings, roof boundaries, vegetation, and
high-contrast point structures. These regions expose complementary
failure modes: insufficient injection blurs small objects and lane
boundaries, whereas excessive injection can duplicate PAN texture in the
multispectral output.

The comparison includes traditional optimization-based methods
\cite{vivone2019bdsd,palsson2014tv}, early CNN models
\cite{masi2016pansharpening,yang2017pannet,he2019dicnn,
deng2021fusionnet}, and recent spatial, frequency, state-space, diffusion,
and cross-scale networks \cite{peng2023u2net,duan2024cannet,
he2025pan,huang2025wfanet,wang2025arc,xing2025sgdiff,
wang2026adlp,cao2026scaleformer}. All enlarged regions use the same
coordinates. The detail-injection maps share one color scale and visualize
\(\lvert\widehat{\mathbf Y}-\mathbf M^{\mathrm{LMS}}\rvert\).

PanWSR reconstructs compact vehicle responses and continuous road
boundaries while retaining a coherent color appearance. Its injection map
contains structured responses along vehicles, lane separators, and
building contours. The response is not uniformly distributed over the
scene, which is consistent with DAHI: each directional feature channel
receives a spatially varying gate. At the same time, broad homogeneous
regions do not acquire a dense replica of the PAN texture, which agrees
with the residual MS anchor and LLFC.

The injection map is a diagnostic visualization, not a full-resolution
error map. A darker map is not automatically better because zero injection
would also produce a dark response while failing to recover spatial
detail. Interpretation must combine the fused RGB appearance, spatial
alignment with PAN, inter-band consistency, and the no-reference indices.
The qualitative behavior in Fig.~\ref{fig:supp_full_visual} is consistent
with the main-paper full-resolution results: PanWSR obtains the lowest
\(D_\lambda^{(K)}\) and \(D_s\) and the highest HQNR among the compared
methods.

\subsection{Additional Discussion and Scope}
\label{sec:supp_discussion}

The code-level formulation clarifies why the four principal components are
complementary rather than interchangeable. Scale recurrence determines
how information moves from a structural estimate to a finer
reconstruction. FCSRC determines what information enters the persistent
state. LLFC constrains the low-frequency reconstruction around an
MS-oriented reference. DAHI controls the directional PAN contribution
after the state has been updated. Removing one component therefore changes
a distinct part of the information flow, which is consistent with the
component ablations in the main paper.

The method also has clear scope boundaries. The reported model uses one
fixed Haar decomposition per stage and a \(4\times\) sensor ratio. Other
wavelet families or scale factors are not evaluated. Local window
attention avoids full-image quadratic complexity, but dependencies beyond
one window are conveyed indirectly through the local branch, recurrent
state, and coarse context. Finally, as with most supervised pansharpening
models, severe PAN/MS misregistration or a large mismatch between training
and deployment sensor responses may reduce performance. These limitations
do not affect the reported protocol, but they define useful directions for
future cross-sensor and registration-aware extensions.

\end{document}